\pdfoutput=1
\documentclass[10pt,twocolumn,letterpaper]{article}
\usepackage[letterpaper,textwidth=6.875in,textheight=8.875in,columnsep=0.3125in,top=1in,headsep=0pt]{geometry}
\usepackage[T1]{fontenc}
\usepackage{times}
\usepackage{amsmath,amssymb,booktabs,multirow,graphicx,array,colortbl,enumitem}
\usepackage[numbers,sort&compress]{natbib}
\usepackage{xcolor}
\definecolor{linkblue}{rgb}{0.21,0.49,0.74}
\usepackage[breaklinks,colorlinks,allcolors=linkblue]{hyperref}
\newcolumntype{L}[1]{>{\raggedright\arraybackslash}p{#1}}
\newcommand{\method}{SARA-3D}
\title{Onboard 3D Spatial Reasoning for Safe and Interactive Language-Guided UAV Planning}
\author{Rongqian Chen$^{1}$ \quad Beomyeol Yu$^{2}$ \quad Jingshuo Li$^{2}$ \quad Ruijie Li$^{2}$ \quad Zeyu Fang$^{1}$ \quad Yiwen Liang$^{1}$ \\
Chuchu Chen$^{2}$ \quad Weidong Cao$^{1}$ \quad Taeyoung Lee$^{2}$ \quad Mahdi Imani$^{3}$ \quad Tian Lan$^{1}$ \\[1ex]
{\small $^{1}$Department of Electrical and Computer Engineering, The George Washington University} \\
{\small $^{2}$Department of Mechanical and Aerospace Engineering, The George Washington University} \\
{\small $^{3}$Department of Electrical and Computer Engineering, Northeastern University}}
\date{}

\begin{document}
\maketitle

\begin{abstract}
We present \method{}, a single language model that lets an indoor drone follow natural-language requests: it understands the room in 3D, plans its own flight, and asks when a request is ambiguous. Its 3D encoder captures the room's occupied and free space, and every object's shape, appearance, extent, and the places from which it can be approached, landed on, or viewed. Given an instruction, it reasons before it acts, writing the target object and the waypoints of each flight leg as a short chain that the drone then flies. When a request is ambiguous, several candidate plans receive similar probability from the planner; a small calibration head reads these probabilities, and \method{} asks the user to choose among the plans, one question per open decision, until the plan is unique, and then flies it. The model is trained in four stages: spatial question answering, imitating expert plans, waypoint-level reinforcement learning with geometric rewards, and fitting the calibration head on the frozen planner. The planning model runs on a Jetson Orin Nano Super that is deployable on the drone. On held-out scenes, it completes 87.2\% of flight tasks, and clarification helps it follow the user's intended plan. In 41 real flights across three scanned scenes, it completes 73.2\% of tasks.
\end{abstract}

\section{Introduction}
Human-robot collaboration depends on robots that can turn a person's goal into safe actions in the physical world. In indoor inspection, search, delivery, and visits to several locations, a user may describe what to do without giving exact coordinates or a flight path. An agentic drone must identify the intended objects, choose where to fly, plan a safe route, and ask when the request has ambiguity. It also makes errors consequential: flying to the wrong object fails the task, and an unsafe route can cause a collision. The drone must make these decisions on the limited computer it carries.

Recent work has given robots parts of this ability. 3D language models can answer spatial questions and identify objects in point clouds \cite{hong2023three,harsh2026ground3d}. Language-guided drone systems can turn instructions into plans or actions \cite{chen2025typefly,cai2025flightgpt}, recent aerial systems can navigate onboard \cite{zheng2026onfly}, and robot planners can ask for help when uncertain \cite{ren2023knowno}. UAVs add several demands to the usual vision-language-action setting. Limited onboard compute calls for a compact, efficient model. A flight must meet clearance and person-avoidance rules along its entire 3D path. Planning that path requires a view of the whole room, including free space and object geometry; individual RGB images show only part of that space and do not directly give metric clearance. Human instructions may also leave the target or action unclear, so the drone must know when to ask instead of guessing. These demands call for spatial understanding, safe flight planning, and clarification to work together onboard.

\begin{figure*}[t]
\centering
\includegraphics[width=\textwidth]{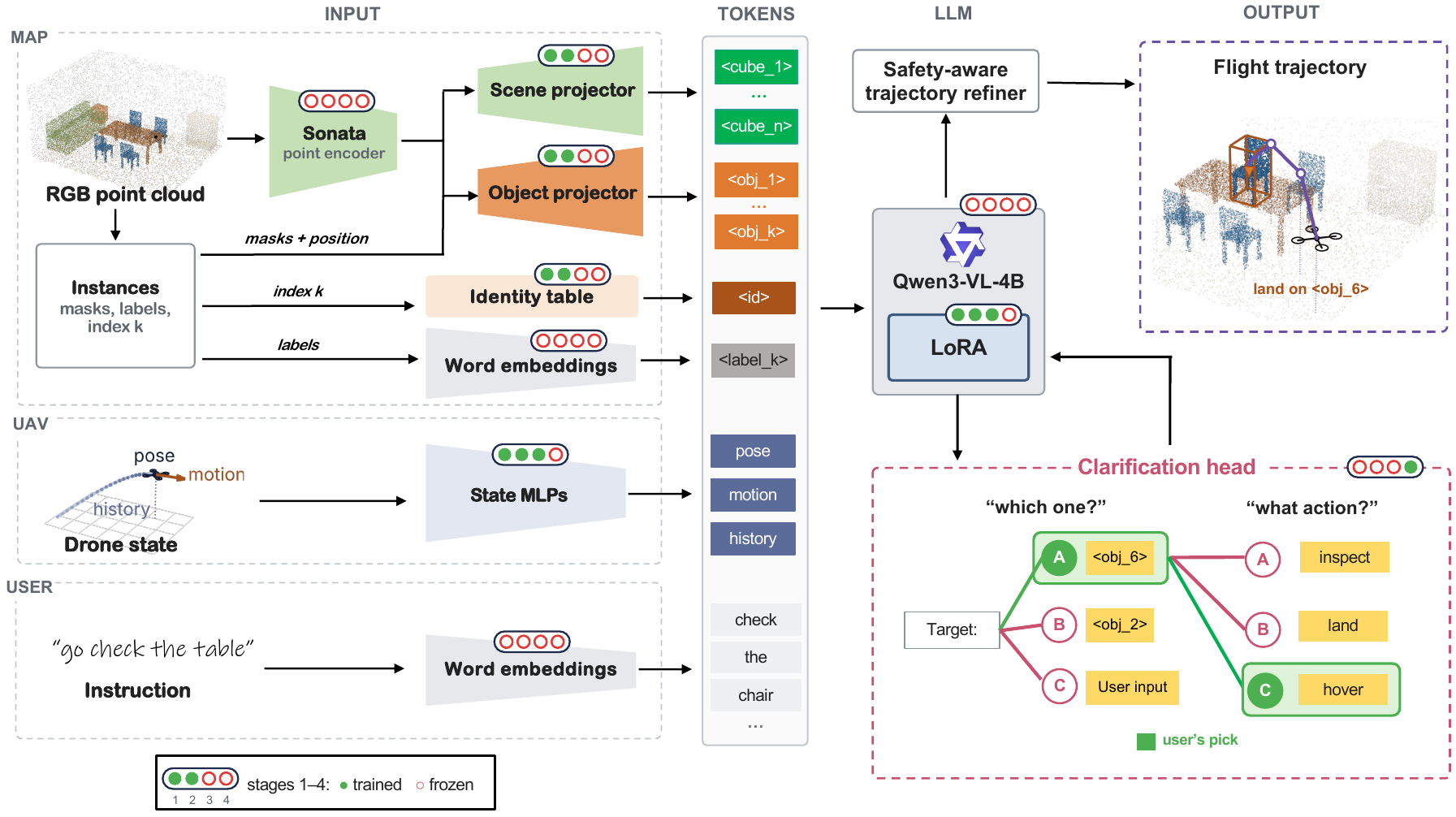}
\caption{Overview of \method{}. The point-cloud map, drone state, and user instruction are encoded for one language model. It answers spatial questions or writes a flight plan; a geometric refiner turns the proposed points into a smooth, safety-aware trajectory. For ambiguous instructions, a clarification head uses the planner's probabilities to ask which object or action the user intends, then feeds the answer back to the planner. Filled and open dots indicate training and freezing across four stages. Sonata runs offboard; the remaining modules run onboard.}
\label{fig:overview}
\end{figure*}

\method{} brings these abilities together around a compact 3D map (Fig.~\ref{fig:overview}). The map gives a language model a global view of the room, its objects, and free space without filling its prompt with coordinates. The model takes in spatial and state information and turns an instruction into a flight plan. A geometric refiner checks the plan against the map, the task rules, and the drone's body before producing a smooth trajectory. When the instruction is ambiguous, the system uses the planner's calibrated uncertainty to ask the user which plan they mean. We train these abilities in stages (Sec.~\ref{sec:training}) and run planning, clarification, and trajectory refinement on the drone's 8\,GB Jetson Orin Nano Super.

Our contributions are:
\begin{enumerate}[leftmargin=1.4em,itemsep=1pt,topsep=2pt,parsep=0pt]
\item \textbf{A compact 3D scene encoder.} Scene and object tokens represent a whole room in about a hundred tokens, support open-vocabulary spatial reasoning, and need no coordinates in the prompt (Fig.~\ref{fig:encoder}).
\item \textbf{A staged language-model planner.} Spatial questions, expert flights, and geometric waypoint rewards teach one model to read 3D scenes and write metric flight plans with better point placement (Secs.~\ref{sec:chain} and~\ref{sec:training}).
\item \textbf{Clarification tied to flight plans.} A calibrated head reads the planner's uncertainty, and an expected-reward rule asks about unresolved choices using plans the drone would actually fly as options.
\item \textbf{Onboard deployment and real flights.} Spatial reasoning, planning, clarification, and trajectory refinement run on an 8\,GB Jetson; flights in scanned scenes with people show that map-based verdicts largely carry over (Sec.~\ref{sec:real}).
\end{enumerate}

\section{Related Work}
\paragraph{3D scenes for language models.} 3D language models answer questions and ground referents \cite{chen2024grounded,harsh2026ground3d} from point features \cite{hong2023three,chen2024ll3da}, multi-view image patches \cite{zhu2025llava3d,zheng2025video3dllm}, or one entry per object \cite{huang2024leo}, which Chat-Scene marks with an identifier token \cite{huang2024chatscene}. Other systems write object centers and sizes into the prompt \cite{fang2024transcrib3d,yang2024llmgrounder}, and a language model fine-tuned on question--answer text alone matches 3D language models on SQA3D \cite{ma2023sqa3d,ma2026really}. \method{} reads frozen Sonata features \cite{wu2024ptv3,wu2025sonata} through one token per occupied 1\,m cube, which carries free space, and one per object, after its identity token and label, with no coordinate written as text.

\paragraph{Language-guided flight.} Aerial vision-and-language navigation benchmarks often use outdoor scenes \cite{liu2023aerialvln,lee2025citynav,gao2026openfly}. IndoorUAV instead studies indoor flight in Habitat, where agents act step by step from camera views without a global map \cite{liu2026indooruav}. We do not evaluate on IndoorUAV because its stepwise observation and action interface does not provide the prebuilt 3D map or full-flight planning task used by \method{}. Language models have steered drones by writing skill programs \cite{chen2025typefly}, marking waypoints in camera images \cite{hu2025seepointfly}, or reasoning over semantic maps \cite{cai2025flightgpt}. OnFly and VLA-AN also run vision-language models onboard a 16\,GB Orin NX and use geometric modules to make their outputs safer: OnFly pairs a semantic-geometric verifier with Fast-Planner, while VLA-AN applies geometric safety correction \cite{zheng2026onfly,wu2025vlaan}. Like them, \method{} uses geometric refinement for safety. Their models process successive camera views to propose local targets or actions. \method{} reads tokens for the whole room's 3D map and writes a multi-leg plan in one pass, ties clarification to that plan, and runs on an 8\,GB Orin Nano Super.

\paragraph{VLA and VLN.} Vision-language-action (VLA) models fine-tune a vision-language model to output robot actions \cite{brohan2023rt2,kim2024openvla,black2025pi0}, some from 3D input \cite{zhen2024vla3d,qu2025spatialvla} or after reasoning in text \cite{zawalski2024ecot}. Vision-and-language navigation (VLN) follows route instructions \cite{anderson2018vln,krantz2020beyond} with models that predict each step from video \cite{zhang2024navid,zhang2025uninavid} or write mid-level moves for a locomotion policy \cite{cheng2025navila}. Both have been fine-tuned further by reinforcement learning \cite{liu2025rl4vla,li2026simplevlarl,qi2025vlnr1,cai2025flightgpt,wu2025vlaan}. FlightGPT and VLA-AN also use supervised fine-tuning followed by GRPO \cite{cai2025flightgpt,wu2025vlaan}. \method{} applies GRPO to the coordinate tokens of each waypoint, using rewards based on the goal region and map clearance, and writes the full flight plan from the room's 3D map.

\paragraph{Asking for clarification.} Embodied agents learn when to ask for help \cite{nguyen2019vnla,singh2022ask4help} and ask which object a user means \cite{shridhar2018ingress,taioli2025coin}, and drones navigate by dialog \cite{fan2023avdn}. KnowNo asks when a planner's conformally calibrated probabilities over candidate next steps leave more than one option \cite{ren2023knowno}; others add retrieved rationales to the prompt \cite{liang2024introspective}, recalibrate by Bayesian inference \cite{mullen2025lbap}, or measure uncertainty from sampled outputs \cite{park2024clara}, and a question can be chosen by the expected value of its answer \cite{rao2018evpi,dong2026voi}. \method{} calibrates its frozen planner's probabilities at the chain's decisions with a small head \cite{guo2017calibration} and asks, by expected reward, one question per open decision, whose options are whole plans.

\section{Method}
\label{sec:method}
Given a RGB colored point-cloud map with object masks and labels, the drone state and flight history, and a user instruction, \method{} produces a trajectory for a separate flight controller (Fig.~\ref{fig:overview}). A 3D map encoder turns the map into compact scene and object tokens (Sec.~\ref{sec:encoder}). A language model uses them to answer spatial questions or write a flight plan: the target and an action and proposed end point for each leg (Sec.~\ref{sec:backbone}). A safety-aware trajectory refiner checks the proposed points against safety rules, then connects them into a smooth trajectory (Sec.~\ref{sec:refine}). If the instruction is ambiguous, a clarification head asks the user to choose among plans drawn from the planner's predictions (Sec.~\ref{sec:jev}). Planning, clarification, and trajectory refinement run onboard.
\subsection{3D Map Encoder}
\label{sec:encoder}
\begin{figure*}[t]
\centering
\includegraphics[width=\textwidth]{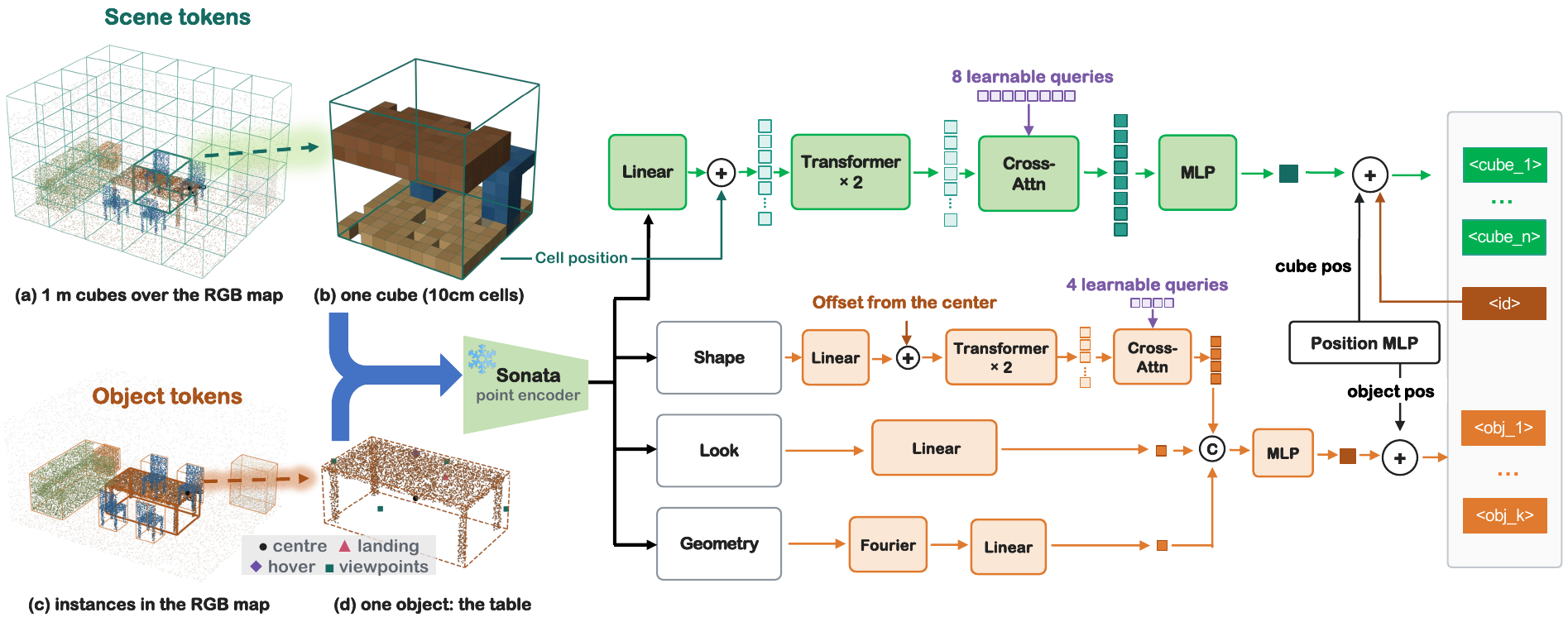}
\caption{3D map encoder. (a,b)~The map is divided into 1\,m cubes; the scene projector summarizes each cube's occupied 10\,cm cells as one scene token. (c,d)~The object projector builds each object's token from its shape, look, and geometry. Both projectors use frozen Sonata features and add position information before their tokens enter the language model. The token sequence also includes each object's identity token.}
\label{fig:encoder}
\end{figure*}

\paragraph{Frozen point features.}
We voxelize the map at 2\,cm and apply the frozen Sonata encoder \cite{wu2025sonata}, a Point Transformer V3 with five stages on grids of 2, 4, 8, 16, and 32\,cm (3, 3, 3, 12, and 3 blocks; 48 to 512 channels). Following its authors, we carry the three coarsest stages back to every voxel and concatenate them, giving 1,088 numbers per voxel. We average these over each 10\,cm cell and project the cell means onto 192 principal components, fitted on 466k cells from 160 training layouts; they keep 85.4\% of the variance and are scaled to unit average variance without whitening. For each object we keep the mean of all its voxels (1,088 numbers) and its own cells: the object's voxels averaged per 10\,cm cell and projected the same way. The encoder runs once per map and is never trained; Fig.~\ref{fig:encoder}(b) shows its cell features on a real room.

\paragraph{Scene tokens.}
The map is divided into 1\,m cubes $B_j$ on a grid anchored at its lowest corner. Every cube with at least one occupied 10\,cm cell becomes a scene token $\langle\mathrm{cube}_j\rangle$, except cubes that contain only ceiling; the ceiling height is given to the state MLPs. Cubes follow a Morton curve, so spatial neighbors stay close in the sequence. A cube's occupied cells $\{(\mathbf{f}_{jr},\mathbf{v}_{jr})\}$ have features $\mathbf{f}_{jr}\in\mathbb{R}^{192}$ and integer places $\mathbf{v}_{jr}\in\{0,\ldots,9\}^{3}$, and are embedded as
\begin{equation}
\mathbf{e}_{jr}=W_f\,\mathrm{LN}(\mathbf{f}_{jr})+E_x(v^x_{jr})+E_y(v^y_{jr})+E_z(v^z_{jr}).
\end{equation}
Empty cells are not embedded, so which places are present encodes occupancy. Two transformer layers (width 256, four heads) let the cells of a cube attend to each other; eight learned queries then attend to the cells, and an MLP maps their concatenated $8\times256$ outputs to the language model token space. These modules form the scene projector (Fig.~\ref{fig:encoder}), and $\langle\mathrm{cube}_j\rangle$ enters the language model as
\begin{equation}
\mathbf{t}_j=s_B\,\mathrm{MLP}\big(\mathrm{Pool}_8(\mathrm{Tr}(\{\mathbf{e}_{jr}\}))\big)+\phi(\mathbf{c}_j)+\textstyle\sum_k w_{jk}\,\mathbf{o}_k .
\label{eq:patch}
\end{equation}
Here $\phi$ is the position MLP, on Fourier features of the cube center $\mathbf{c}_j$, whose last layer starts at zero, $\mathbf{o}_k$ is the embedding of the identity token of object $k$ (described below), and $w_{jk}$ is the share of the cube's voxels that belong to object $k$, which ties names to places. The scale $s_B$ is initialized so that token norms match the word embeddings. A room yields 60--90 scene tokens at the median and a building floor about 500.

\paragraph{Object tokens.}
Each map instance with at least 30 points becomes an object entry; floor, walls, and ceiling are excluded. Entries are ordered by distance from the drone. Each contains a learned identity token $\langle\mathrm{id}_k\rangle$, its label $\langle\mathrm{label}_k\rangle$ (the category name as text), and an object token $\langle\mathrm{obj}_k\rangle$ (Fig.~\ref{fig:encoder}(d)). The identity token's embedding $\mathbf{o}_k$ comes from an identity table and also names the object in answers and plans. The object projector builds the object token from the object's shape, look (its mean Sonata feature), and geometry, such as its size and possible landing and viewing points, and the position MLP places it in the map. Category names remain ordinary words, allowing the map to use an open vocabulary.

\subsection{State tokens}
\label{sec:state}
The state MLPs (Fig.~\ref{fig:overview}) encode the drone's state using Fourier features. A pose token holds its current position and the ceiling height. A motion token adds the current velocity and the time since takeoff. We also use up to 20 history tokens to describe where the drone has flown. Sixteen sample the flight at equal time intervals from takeoff. Four more record the states 2.0, 1.5, 1.0, and 0.5\,s ago, when available, to capture recent motion. Each history token contains the past position relative to the current one, the past velocity, and how long ago that state occurred. At takeoff there is no history and the current velocity is zero, so the start state cannot reveal the expert's first motion.

\subsection{Language backbone and reasoning chains}
\label{sec:backbone}
We use the text model of Qwen3-VL-4B with Ground3D-LMM weights \cite{harsh2026ground3d}. Its backbone is frozen, with rank-32 LoRA adapters added to its attention and MLP layers. The model reads the system prompt, the map tokens, the drone state, and the user's instruction in that order. At each step, its word head scores text tokens and the learned identity table scores the map's objects. A single softmax chooses among both, so the model can write words and refer to objects in the same output. Stage 1 trains 104.2\,M parameters in total.

\paragraph{Flight plans as reasoning chains.}
\label{sec:chain}
For a flight instruction, the model first names the target object or objects. It then writes one line for each leg of the flight, for example
\begin{flushleft}\footnotesize\ttfamily
\hspace*{1em}Target: <id\_7>\\
\hspace*{1em}Leg 1: land on <id\_7> at (-2.44, 1.41, 0.71)\\
\hspace*{1em}Leg 2: return to (-1.01, -2.08, 1.62)
\end{flushleft}
Each leg says what the drone should do and where it should end. It may stop beside an object, hover above it, land on it, view it from a specified side, approach a person, move by a given distance, or return to the start. The chain records the decisions set by the instruction: the objects, their order, the action at each, the viewing side, and the height. 

\subsection{Safety-aware trajectory refinement}
\label{sec:refine}
The language model proposes waypoints, but they are not yet a safe flight. The safety-aware trajectory refiner is a deterministic geometric module that takes the map, the task rules, and the drone's size and produces the trajectory sent to the controller. It checks each proposed point and the path to it, moves points that violate a rule or lack clearance, and routes around obstacles when a straight segment is unsafe. It then smooths the route and checks its clearance. If no feasible point exists for a stop, the refiner skips it and records the change. It does not change the chosen objects, their order, or the action at each stop. 

\subsection{Clarification with a frozen planner}
\label{sec:jev}
The user can resolve discrete choices in a flight plan: which objects to visit and what to do at each one. We keep the planner frozen and read its probabilities as it writes the \texttt{Target:} line, retaining likely sets of objects, including multi-object targets. For each candidate set $k$, we also read the probabilities of the first leg's action $m$. A 56k-parameter head calibrates these probabilities into a plan distribution $q(k,m)=q(k)q(m\mid k)$. From the written chain, the head also calibrates the planner's probabilities $q_i$ of the action at each later leg $i$ that ends at an object.

Without asking, we choose the target set and first-leg action with the highest probability. The estimated chance that this choice matches the user's intent is $\max_{k,m}q(k,m)$. We ask the question $Q$ of highest value only when its value is higher:
\begin{equation}
P_{\mathrm{hit}}+(1-P_{\mathrm{cov}})(\rho-c_n)-c_a-c_o\,n>\max_{k,m}q(k,m).
\end{equation}
Here $P_{\mathrm{hit}}$ is the chance that the answer gives the intended plan, $P_{\mathrm{cov}}$ is the chance that the intended choice is offered, and $\rho$ is the planner's accuracy after the user rephrases. The remaining terms charge for asking, offering $n$ options, and rephrasing. A question can ask about the target, the action, or the whole plan. The user's choice is written into the chain, and the frozen planner completes it. With the $q_i$, the same rule may then ask about one later leg, and the planner rewrites the chain from that leg with the answer. If no option fits, the user may rephrase.

\section{Training}
\label{sec:training}
We train \method{} in four stages, each building on the last. Stage 1 teaches the model to read the 3D map by answering spatial questions. Stage 2 teaches it to write flight plans and learn from expert data. Stage 3 uses a geometric reward to place waypoints more reliably. Finally, stage 4 fits the clarification head while keeping the planner frozen, so the system can ask when a request is unclear.

\paragraph{Data.} The simulated rooms come from 2,231 scanned indoor scenes of ScanNet \cite{dai2017scannet}, MultiScan \cite{mao2022multiscan}, S3DIS \cite{armeni2016s3dis}, and HM3D \cite{ramakrishnan2021hm3d}. Each scene is a colored point cloud with the dataset's own object masks and category labels. From each scene we make four layouts: the original scan; the scan with a synthetic person added where one fits; the scan rotated by $90^\circ$ with up to three objects moved, removed, or duplicated; and the scan rotated by $180^\circ$ with such changes and a person. This gives 8,924 layouts. We hold out 256 scenes, about 11.5\%, chosen by a hash of the scene name. All four layouts of a scene go to the same side, and no held-out scene is used in training.

\paragraph{Stage 1: learning to read the 3D tokens.} We first teach the model to understand the scene represented by its 3D tokens. It answers spatial questions generated from the training layouts. The answers come directly from the map, so no manual labels are needed. The questions cover 33 families in five groups. Environment questions ask whether a 10\,cm cell is occupied, how much clearance a point has, or whether a straight flight or waypoint stays 0.15\,m clear. Object geometry questions ask for an object's position, size, or top, or where the drone should land on, hover over, or stop beside it. Finding-object questions ask which object an instruction or description refers to, ask the model to name an object shown without its label, or ask it to list or count objects. Relation questions ask what is on or near an object, what it rests on, which object is nearest, or how far apart two objects are. Drone questions ask how far an object is from the drone, which object is nearest, whether it is above or below, or which of two is closer. Each family has 10--14 phrasings, with two reserved for held-out evaluation. One fifth of the objects are shown without their category word. Each training sequence contains one layout and eight questions. Over 16,000 steps, the model sees about 1.7\,M sequences and 13.7\,M questions, generated when sampled. We train the projectors, the identity table, and LoRA with cross-entropy on the answer tokens.

\paragraph{Stage 2: learning from expert flights.} Stage 2 teaches the model to turn an instruction into the flight-plan chain described in Sec.~\ref{sec:chain}. The expert data are 295,030 tasks on the training layouts, up to 40 per layout, in twelve families: single-object tasks (go to, hover above, land on, deliver to, inspect, or pick one of several by comparison), relative moves, approaching a person, and multi-object tasks (sets, every object of a category, tours, and compound instructions). Each task has an expert flight planned on the map, and its chain is read off that flight. We fine-tune the stage-1 model (LoRA, projectors, identity table, and state MLPs) to write the expert chain with token cross-entropy for 6,000 steps, about 0.47\,M chains. In 60\% of the samples the drone starts partway through the expert flight, half of the instructions are paraphrased, and one sequence in five holds stage-1 questions to keep the spatial answers.

\paragraph{Stage 3: learning from geometric rewards.} After imitation, the model often chooses the right objects and actions but places some waypoints too close to obstacles or too far from their targets. Stage 3 improves these coordinates using a reward based on the goal region and map clearance. Half of the training prompts use a random free takeoff point to make planning robust to the starting position. The reward uses a 0.10\,m collision radius and treats points within 0.80\,m of a person as having zero clearance. We apply group-relative policy optimization (GRPO) \cite{shao2024deepseekmath} one waypoint at a time. For each point $p$, we resample its coordinate tokens $K=8$ times while keeping the rest of the chain fixed, and score each sample:
\begin{equation}
r(p)=\begin{cases}
-2, & p\notin G,\\
\max\{{-1.5},\,20(c-r_{\mathrm{hit}})\}, & c<r_{\mathrm{hit}},\\
\min(c-r_{\mathrm{hit}},\,m)/h, & \text{otherwise}.
\end{cases}
\end{equation}
Here $G$ is the region that meets the leg's goal, $c$ is map clearance (zero within 0.80\,m of a person), $m$ is the distance inside $G$, $h$ is half the valid target window (0.125\,m beside an object), and $r_{\mathrm{hit}}=0.10$\,m. Landing points are scored by clearance alone, reaching 1 at 5\,cm beyond $r_{\mathrm{hit}}$. We normalize advantages across the eight samples and the greedy point. Only $p$'s coordinate tokens receive the GRPO gradient; an expert imitation loss (weight 0.2) preserves the rest of the plan. On 400 held-out tasks, we select the checkpoint maximizing the share of points that meet their goal minus the share within $r_{\mathrm{hit}}$ of an obstacle.

\paragraph{Stage 4: learning when to ask.} We train the clarification head without changing the planner. The training tasks come from rooms the planner has not seen. We make a request ambiguous by replacing a specific object with its category or leaving out an action, including one in a later leg. The original clear instruction gives the intended objects and actions. For each request, the frozen planner scores candidate object sets and actions. We train the head with cross-entropy to calibrate these scores for the target set, the first action, and later actions. The head is trained on intended plans, not example questions. At run time, the decision rule in Sec.~\ref{sec:jev} uses its calibrated probabilities to decide whether to ask and which likely candidates to offer.

\section{Experiments}
\label{sec:experiments}
\begin{figure*}[t]
\centering
\includegraphics[width=\textwidth]{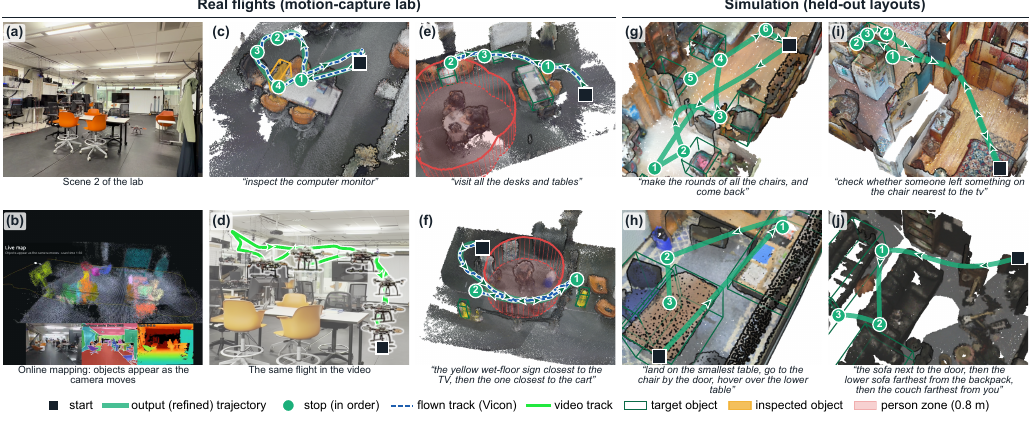}
\caption{Real and simulated flights. (a,b)~A lab scene and its 3D scan. (c,d)~An inspection flight shown on the scan and in recorded video. (e,f)~Two more real flights near people. Green lines show refined trajectories; dashed blue lines show Vicon tracks. (g--j)~Held-out simulated scenes from MultiScan, S3DIS, HM3D, and ScanNet. Requests appear below the flights; numbers mark the order of stops.}
\label{fig:flights}
\end{figure*}
\paragraph{Implementation.} We train all stages using four NVIDIA H100 GPUs (80\,GB each) per run. Perception runs off board. An online open-vocabulary instance-mapping method builds the scan from an RGB-D stream and camera poses by grouping class-agnostic masks across views into 3D object instances. We compute the scan's Sonata features once on an H100. The 4-bit planner, clarification head, and trajectory refinement run on the drone's NVIDIA Jetson Orin Nano Super (8\,GB). The refined trajectory is sent to the flight controller as position setpoints. We set up the real scenes in a lab with a Vicon motion-capture system. Vicon tracks both the mapping camera and the drone, so the map and the flight share one coordinate frame. The controller follows the setpoints using Vicon feedback and logs the drone's position as the flown track. Figure~\ref{fig:flights} shows example flights in the lab and in simulation.


\subsection{Spatial understanding}
\label{sec:spatial}
Table~\ref{tab:qa} shows that the final model answers 88.3\% of spatial questions on held-out scenes, close to the stage-1 checkpoint's 88.8\%. This suggests that the later training stages preserve what the model learned in stage 1. It performs similarly on new and familiar phrasings. Table~\ref{tab:occ} tests how well the model distinguishes empty from occupied space. It identifies empty space well at least 0.20\,m from a surface, but is less reliable within 0.10\,m of one, the collision radius.


Two tests on held-out scenes check what the model learns from each object token $\langle\mathrm{obj}_k\rangle$. Without an object's category label, it names the object correctly in 87.3\% of cases. To test position, we swap the object tokens of two objects of different categories, leave all other tokens in place, and ask where one object is. Across 160 pairs, the answer lies within 5\,cm of the named object's center in 98.1\% of cases before the swap and within 5\,cm of the other object's center in 98.8\% after it.

\begin{table}[t]
\centering
\caption{Accuracy on spatial questions from 256 held-out scenes (\%, Wilson 95\% intervals), grouped by question family. We compare the final model with its stage-1 checkpoint; 29\% of questions use phrasings not seen in training.}
\label{tab:qa}
{\scriptsize%
\begin{tabular}{lrcc}
\toprule
Group (families) & $n$ & \method{} (final) & Stage 1\\
\midrule
Environment (6) & 573 & 80.3 $\pm$ 3.3 & 81.3\\
Object geometry (7) & 477 & 94.3 $\pm$ 2.1 & 92.0\\
Finding objects (8) & 510 & 90.2 $\pm$ 2.6 & 91.8\\
Relations (8) & 332 & 87.3 $\pm$ 3.6 & 90.1\\
Drone (4) & 156 & 95.5 $\pm$ 3.4 & 94.9\\
\midrule
All (33) & 2,048 & 88.3 $\pm$ 1.4 & 88.8\\
\quad unseen phrasings & 594 & 89.1 & 88.2\\
\quad seen phrasings & 1,454 & 88.0 & 89.6\\
\bottomrule
\end{tabular}}%
\caption{Accuracy (\%) of the final model on 10\,cm occupancy questions from held-out scenes, by the queried cell's distance to the nearest surface.}
\label{tab:occ}
{\scriptsize%
\begin{tabular}{cccc}
\toprule
\multirow{2}{*}{Occupied} & \multicolumn{3}{c}{Empty, distance to the nearest surface}\\
\cmidrule(lr){2-4}
 & $<$0.10\,m & 0.10--0.20\,m & $\geq$0.20\,m\\
\midrule
71.6 & 45.6 & 70.4 & 92.6\\
\bottomrule
\end{tabular}}
\end{table}

\subsection{Ablation study on 3D encoder}
\label{sec:abl_encoder}
\begin{table}[t]
\centering
\caption{Stage-1 encoder ablation on 2,048 held-out questions from 33 families. Accuracy is in percent; Tokens are average scene-input tokens. Ground Truth supplies the correct scene facts as text and is shown for reference. Bold marks the best of the three 3D-token variants.}
\label{tab:encoder}
\scriptsize
\setlength{\tabcolsep}{4pt}
\begin{tabular}{lrccccccc}
\toprule
Scene input & Tokens & Env. & Geom. & Find. & Rel. & Drone & All\\
\midrule
\rowcolor{gray!15}\method{} & 173 & \textbf{77.8} & 90.4 & 84.2 & \textbf{79.4} & \textbf{87.9} & \textbf{83.5}\\
Objects only & 61 & 69.8 & \textbf{91.5} & \textbf{89.4} & 70.5 & 85.9 & 81.3\\
Scene only & 114 & 76.0 & 28.1 & 62.9 & 54.0 & 70.2 & 57.1\\
\midrule
Ground Truth & 2,354 & 78.6 & 73.2 & 81.2 & 67.1 & 92.9 & 76.4\\
\bottomrule
\end{tabular}
\end{table}
We test whether both parts of the 3D encoder are needed by training stage 1 with object tokens only or scene tokens only. All three variants answer the same 2,048 held-out questions (Tab.~\ref{tab:encoder}). The Ground Truth row is a reference: the model is directly given the correct scene information needed to answer the questions as text, including object labels, positions, and sizes.

With both token types, \method{} answers 83.5\% of questions, compared with 81.3\% for object tokens only and 57.1\% for scene tokens only. It also exceeds the Ground Truth reference (76.4\%) while using 173 scene-input tokens on average, versus 2,354. Scene tokens improve environment questions (77.8\% with both types versus 69.8\% with objects only), while object tokens are essential for object geometry (90.4\% with both versus 28.1\% with scene tokens only).

\begin{table}[t]
\centering
\caption{Instruction following on 1,636 held-out tasks (\%). All methods use the same refinement; the task judge computes SR. Rest: task start; Random: shared free start. SR: success; CR: collision; Reach: goal met. Bold: best result.}
\label{tab:results}
{\scriptsize
\setlength{\tabcolsep}{2pt}
\begin{tabular}{lcccccc}
\toprule
& \multicolumn{3}{c}{Rest} & \multicolumn{3}{c}{Random start}\\
\cmidrule(lr){2-4}\cmidrule(lr){5-7}
Method & SR $\uparrow$ & CR $\downarrow$ & Reach $\uparrow$ & SR $\uparrow$ & CR $\downarrow$ & Reach $\uparrow$\\
\midrule
Text, Qwen3-VL-4B & 61.4 & 8.6 & 61.5 & 56.7 & 11.9 & 60.1\\
Text, Qwen3-32B & 62.5 & 8.3 & 62.5 & 58.7 & 11.9 & 62.3\\
Ground3D-LMM & 33.7 & 8.6 & 33.7 & 29.9 & 12.7 & 32.7\\
\midrule
\method{} stage 2 (imitation) & 83.2 & 3.9 & 84.3 & 78.7 & 8.0 & 82.5\\
\method{} stage 3 (RL) & \textbf{87.2} & \textbf{3.6} & \textbf{88.4} & \textbf{82.1} & \textbf{7.5} & \textbf{86.3}\\
\bottomrule
\end{tabular}}
\caption{Effect of safety-aware refinement on 400 held-out tasks (\%); Target: correct objects, for tasks that name objects. Other metrics follow Tab.~\ref{tab:results}.}
\label{tab:refine}
{\scriptsize
\setlength{\tabcolsep}{4pt}
\begin{tabular}{lcccc}
\toprule
Setting & Target $\uparrow$ & Reach $\uparrow$ & SR $\uparrow$ & CR $\downarrow$\\
\midrule
Proposed waypoints & 94.2 & 79.8 & 68.8 & 16.2\\
Full refinement (ours) & 94.2 & \textbf{90.8} & \textbf{90.5} & \textbf{1.5}\\
\bottomrule
\end{tabular}}
\end{table}

\begin{table*}[t]
\centering
\begin{minipage}{0.62\textwidth}
\centering
\caption{Clarification on held-out requests (\%). Plan: correct target set and first action. All: every plan decision correct, including after rephrasing. Asked: requests with at least one question.}
\label{tab:clar}
\scriptsize\setlength{\tabcolsep}{3.5pt}
\begin{tabular}{lrccccc}
\toprule
& & \multicolumn{2}{c}{Planner alone} & \multicolumn{3}{c}{\textbf{With clarification (Ours)}}\\
\cmidrule(lr){3-4}\cmidrule(lr){5-7}
Request & $n$ & Plan & All & Plan & All & Asked\\
\midrule
\textbf{Clear requests} & & $\boldsymbol{\uparrow}$ & $\boldsymbol{\uparrow}$ & $\boldsymbol{\uparrow}$ & $\boldsymbol{\uparrow}$ & $\boldsymbol{\downarrow}$\\
\quad One object & 1,512 & 94.9 & 87.4 & 98.4 & 91.5 & 11.2\\
\quad Several objects & 988 & 94.3 & 94.0 & 98.4 & 96.5 & 11.6\\
\quad Plural alone & 262 & 93.1 & 92.0 & 98.1 & 95.8 & 3.4\\
\midrule
\textbf{Unclear requests} & & $\boldsymbol{\uparrow}$ & $\boldsymbol{\uparrow}$ & $\boldsymbol{\uparrow}$ & $\boldsymbol{\uparrow}$ & $\boldsymbol{\uparrow}$\\
\quad Category only & 683 & 38.5 & 35.9 & 94.7 & 91.9 & 88.4\\
\quad No action & 1,034 & 28.3 & 28.0 & 95.5 & 92.5 & 87.4\\
\quad Both open & 481 & 11.9 & 11.2 & 97.8 & 90.4 & 98.5\\
\quad Several, one by category & 478 & 40.4 & 40.2 & 84.0 & 81.2 & 75.1\\
\quad Compound, vague second action & 176 & 92.6 & 34.1 & 97.5 & 69.9 & 58.0\\
\quad Compound, second action elided & 176 & 92.0 & 33.5 & 97.0 & 63.1 & 47.2\\
\midrule
All requests & 5,790 & 64.6 & 58.6 & 96.3 & 90.3 & --\\
\bottomrule
\end{tabular}
\end{minipage}

\caption{Real flights in three scenes. SR: successful flights; Col.: mean share of flight time failing the collision test; Agree: agreement between the map check before flight and the flown result. Asked: flights with a question; Tokens and Write: chain length and Jetson writing time. RMS: root-mean-square distance from the flown Vicon track to the planned trajectory; $\le$10\,cm: share of flight time when this distance is at most 10\,cm. Jerk: relative to hover. Clear. and Person: minimum distance from the drone's body to the scan and a person; Zone: flights entering a person's safety zone. Tokens, Write, RMS, and Jerk are medians; distances are minima.}
\label{tab:real}
\scriptsize\setlength{\tabcolsep}{3pt}
\begin{tabular}{lrrrrrrrrrcrrr}
\toprule
 & & \multicolumn{3}{c}{Outcome} & \multicolumn{3}{c}{Onboard} & \multicolumn{2}{c}{Tracking} & Smoothness & \multicolumn{3}{c}{Safety}\\
\cmidrule(lr){3-5}\cmidrule(lr){6-8}\cmidrule(lr){9-10}\cmidrule(lr){11-11}\cmidrule(lr){12-14}
Scene & Flights & SR\,$\uparrow$ & Col.\,$\downarrow$ & Agree\,$\uparrow$ & Asked & Tokens & Write & RMS\,$\downarrow$ & $\le$10\,cm\,$\uparrow$ & Jerk\,$\downarrow$ & Clear.\,$\uparrow$ & Person\,$\uparrow$ & Zone\,$\downarrow$\\
 & & (\%) & (\%) & (\%) & (\%) & & (s) & (cm) & (\%) & ($\times$\,hover) & (m) & (m) & (\%)\\
\midrule
1 (meeting room) & 11 & 54.5 & 0.00 & 90.9 & 36.4 & 119 & 29.7 & 5.3 & 93.2 & 1.30 & 0.118 & 0.85 & 0.0\\
2 (office) & 15 & 73.3 & 0.00 & 86.7 & 20.0 & 73 & 18.6 & 5.0 & 96.0 & 1.22 & 0.104 & 0.89 & 0.0\\
3 (construction area) & 15 & 86.7 & 0.61 & 80.0 & 53.3 & 46 & 11.8 & 4.5 & 97.5 & 1.35 & 0.129 & 0.88 & 0.0\\
\midrule
All & 41 & 73.2 & 0.22 & 85.4 & 36.6 & 70 & 17.7 & 5.0 & 95.8 & 1.32 & 0.104 & 0.85 & 0.0\\
\bottomrule
\end{tabular}
\end{table*}

\subsection{Instruction following}
\label{sec:following}
Table~\ref{tab:results} compares \method{} with three baselines on 1,636 tasks from 409 held-out layouts. The baselines first identify the requested objects: Qwen3-VL-4B and Qwen3-32B read object labels, centers, and sizes as text, while Ground3D-LMM grounds references in the scan. A conventional planner then follows the task's legs and actions, placing waypoints on the chosen objects by the expert's rules. All methods use the same safety refiner and are tested from the task start and a shared random free start. The task judge computes SR for every method.

From the task start, \method{} succeeds on 87.2\% of tasks with 3.6\% collisions. It outperforms all three baselines, each of which has more than twice its collision rate. Stage 3 raises success from 83.2\% to 87.2\%, while collisions change from 3.9\% to 3.6\%. From random starts, \method{} succeeds on 82.1\%; all methods lose 3.8--5.6 points, mostly on relative moves. In those tasks, 23.1\% of targets from random starts lie within the collision radius.

Table~\ref{tab:refine} isolates the refiner on 400 paired tasks. Without refinement, the proposed waypoints yield 68.8\% success and 16.2\% collisions; after refinement, success rises to 90.5\% and collisions fall to 1.5\%. Reach also improves from 79.8\% to 90.8\%, while target selection stays at 94.2\%. The refiner improves the points and the paths between them without changing the chosen objects.

\subsection{Clarification}
\label{sec:clar}

In Table~\ref{tab:clar}, we test 5,790 requests from rooms separate from those used to fit the head (4,702 requests). Unclear requests name an object only by category, omit an action, or describe an action vaguely. Clarification raises full-plan accuracy from 58.6\% to 90.3\%. It asks on 75.1--98.5\% of unclear one-step requests but at most 11.6\% of clear ones.

The head reduces expected calibration error from 23.8\% to 6.4\%; using raw planner probabilities yields only 70.2\% fully correct plans. Two-step requests remain harder: full-plan accuracy reaches 69.9\% and 63.1\% for the two compound types, but about half receive no question. When one of several objects is named only by category, the intended plan is among the candidates 72.8\% of the time and full-plan accuracy is 81.2\%.

\subsection{Real flights and onboard performance}
\label{sec:real}
We flew \method{} 41 times in three scanned scenes in a motion-capture lab (Fig.~\ref{fig:flights}a--f, Tab.~\ref{tab:real}). Scene~1 is a meeting room with two seated people, scene~2 an office with three people at a round table, and scene~3 a construction area with a person inside an L-shaped barrier. All three used the same planner. The motion-capture system (Vicon) tracked both the RGB-D mapping camera and the drone, so the map and flight shared one coordinate frame. The map's object instances were named by hand. From a hover, the Jetson wrote the plan, an operator answered any question, and the refiner accounted for the drone's 0.426\,m body. We computed success on both the planned trajectory in the map and the flown track using the same task rules. A stop with no legal point was skipped and counted as correct.

Across the 41 flights, 73.2\% succeeded, compared with 87.2\% in simulation. The map's verdict before takeoff matched the flown result for 85.4\% of flights. Two flights collided, both behind a ladder in scene~3 where the scan had no data: their tracks entered this unseen space by 4.4 and 6.9\,cm, above the allowed 2\,cm. Of all flights, 17.1\% failed both the map check and the real-flight check, while 9.8\% failed only in flight. The latter include those two collisions, an early stop, and a view that landed on the boundary between two sides of a whiteboard.

The drone stayed at least 0.104\,m from scanned surfaces, just above the 0.10\,m collision radius. No flight entered the 0.8\,m zone around a person; the closest approach across all 41 flights was 0.85\,m. In scenes~2 and~3, the refiner skipped 13.9\% of proposed points, mostly at objects in person zones or on a side facing a person. The flown track stayed within 10\,cm of the planned trajectory for 95.8\% of the flight time, with a median RMS error of 5.0\,cm. Its jerk was 1.32 times that measured during hover. In other words, flying the trajectory produced only about 30\% more jerk than hovering in place.

On 140 prompts, the 4-bit Jetson planner and bf16 server planner chose the same action in 89.3\% of cases and the same leading target in 94.3\%; their question rates were 61.4\% and 60.7\%. Reading candidate plans took 2.5--4.2\,s with the map cached or 3.3--8.7\,s from a new position, which changes the object order and requires a new map prefill. Writing a 22-token one-leg chain took 5.9\,s, and a 42-token chain took 11\,s; memory use was 6.2 of 7.6\,GB. In the real flights, the planner asked a question before 36.6\% of takeoffs, and the median chain took 17.7\,s to write.

\section{Conclusion and Future Work}
\method{} uses compact 3D scene tokens to plan indoor flights and ask for clarification when a request is unclear. Its planner, clarification head, and safety refiner run on the drone's Jetson. Results in held-out scenes and 41 real flights show that the system can follow instructions while respecting safety rules. Perception still runs off board, and planning requires a map built before flight, so the system cannot yet respond to changes in the scene. Future work will bring perception onto the drone's GPU, update the map and plan during flight, and test the system outdoors.

{\small\bibliographystyle{ieeenat_fullname}\bibliography{references}}

\clearpage
\appendix

The appendix gives the details behind the main text: the dataset (Sec.~\ref{app:data}), the task families (Sec.~\ref{app:tasks}), the spatial question families of stage 1 (Sec.~\ref{app:qa}), the encoder and the token sequence (Sec.~\ref{app:enc}), the flight chain (Sec.~\ref{app:chain}), trajectory refinement (Sec.~\ref{app:refiner}), training (Sec.~\ref{app:train}), clarification (Sec.~\ref{app:clar}), the onboard system (Sec.~\ref{app:onboard}), and real-flight requests (Sec.~\ref{app:real}).

\section{Dataset}
\label{app:data}
Table~\ref{tab:data} lists the scenes. Four public sources supply labelled indoor point clouds with instance masks and category names.

\begin{table}[h]
\centering
\caption{Scenes and layouts per source (ScanNet: 1,509 scans of 704 rooms).}
\label{tab:data}
\resizebox{\columnwidth}{!}{%
\begin{tabular}{lrrrr}
\toprule
Source & Scenes & Layouts & Train scenes & Held-out scenes\\
\midrule
ScanNet \cite{dai2017scannet} & 1,509 & 6,036 & 1,345 & 164\\
MultiScan \cite{mao2022multiscan} & 273 & 1,092 & 242 & 31\\
S3DIS \cite{armeni2016s3dis} & 272 & 1,088 & 241 & 31\\
HM3D \cite{ramakrishnan2021hm3d} & 177 & 708 & 147 & 30\\
\midrule
Total & 2,231 & 8,924 & 1975 & 256\\
\bottomrule
\end{tabular}}
\end{table}

\paragraph{ScanNet v2 \cite{dai2017scannet}.} 1,509 RGB-D scans of 704 rooms (bedrooms, offices, bathrooms, classrooms, lounges), reconstructed from a tablet depth sensor at 1--3\,cm point spacing, often without a ceiling; instances are whole objects, labelled with the ScanNet200 category names; a room scanned several times appears as several scenes.

\paragraph{MultiScan \cite{mao2022multiscan}.} 273 scans of 117 indoor sites, each scanned two or three times with objects moved and doors or drawers opened between scans, from a tablet LiDAR; instances are objects with text labels, and articulated parts (doors, drawers, windows, lids) are marked.

\paragraph{S3DIS \cite{armeni2016s3dis}.} 272 rooms of six areas in three office buildings (offices, conference rooms, hallways, lobbies, storage rooms, restrooms), complete with ceilings, labelled with 13 categories (ceiling, floor, wall, beam, column, window, door, table, chair, sofa, bookcase, board, clutter), so most small objects are ``clutter''.

\paragraph{HM3D \cite{ramakrishnan2021hm3d}.} For each of 177 houses with semantic annotations, the rooms of its largest floor (at least two labelled rooms, floor heights within 0.6\,m) are merged into one multi-room scene of 101--1,131 instances (median 406), labelled with the 40 HM3D categories; these floors are the largest maps and the only ones that span several rooms.

\section{Task families}
\label{app:tasks}
We generate flight requests in twelve task families, covering actions at one object, visits to several objects, relative moves, and requests involving a person. Each layout supplies up to 40 tasks, drawn using the shares in Table~\ref{tab:app_tasks}. An expert flight is planned on the map for each task, and tasks without a valid expert flight are discarded. The table gives an example request and the goal used to judge each family. A flight succeeds only if it meets that goal, stays at least 0.10\,m from scanned surfaces, and keeps at least 0.8\,m from a person.

\begin{table*}[t]
\centering
\caption{Task families. Share: sampling weight within each group. Success: the required outcome in addition to the common safety rules.}
\label{tab:app_tasks}
\small
\begin{tabular}{@{}lrL{5.0cm}L{8.6cm}@{}}
\toprule
Family & Share & Example & Success\\
\midrule
\multicolumn{4}{@{}l}{\emph{Single object}}\\
goto & 20\% & ``go to the sofa'' & ends within 0.35\,m of the object's points\\
hover & 10\% & ``hover above the table'' & ends over the object, 0.12--0.30\,m above its highest point under the drone, or within 0.35\,m of its points (doors and screens have no top)\\
land & 10\% & ``land on the table'' & ends over the object, $-0.01$ to $0.05$\,m above its surface\\
deliver & 12\% & ``bring this to the desk'' & lands as in land, then ends within 0.2\,m of the start\\
inspect & 18\% & ``check the stove'' & comes within 0.35\,m of the object, no higher than 0.2\,m above its top, on every side the expert could reach ($\pm x$, $\pm y$; at least three), then ends within 0.2\,m of the start\\
move & 12\% & ``go up 30\,cm'', ``move 1 0 0.5'' & ends within 0.15\,m of the start plus the displacement (map axes)\\
person & 8\% & ``go to the person'', ``come to me'' & ends 0.8--1.2\,m from the person\\
tour & 10\% & ``go to the fridge, then the sink'' & comes within 0.35\,m of each of 2--3 objects in the given order; ends at the last, or within 0.2\,m of the start if asked\\
\midrule
\multicolumn{4}{@{}l}{\emph{Several objects}}\\
set & 25\% & ``go to the toilet and the tv monitor'' & comes within 0.35\,m of each of 2--3 objects in any order; ends at one of them, or back at the start if asked\\
every & 25\% & ``visit all the chairs'' & as set, for every object of one category (2--6 of them)\\
compound & 25\% & ``fly to the cupboard next to the toilet, then land on the bed nearest to the chair'' & performs 2--3 steps (goto, hover, or land, at least two kinds) in the given order, as defined above; ends doing the last, or back at the start if asked\\
among & 25\% & ``hover above the second closest chair to you'' & as goto, hover, or land (55, 25, 20\%), for one of 2--8 objects of a category that the instruction singles out by comparison\\
\bottomrule
\end{tabular}
\end{table*}

\section{Spatial question families}
\label{app:qa}
Stage 1 uses questions generated from the 3D map to teach the model what is in the room and where it can fly. Table~\ref{tab:app_qa} groups the 33 families by environment, object geometry, object finding, spatial relations, and the drone's position relative to objects. Answers come from the map, and questions with unclear answers are skipped. Each family has several phrasings, including ones reserved for evaluation. The table shows an example question, its answer form, the scoring tolerance, and how often the family is sampled. A training sequence contains eight questions from one layout.

\begin{table*}[t]
\centering
\caption{Stage-1 question families. $p$, $a$, $b$: positions written with two decimals; $o$: an object, written as its identity token \texttt{<id\_k>} or, when its category is unique in the scene, as ``the sofa'' (35\% of the time). Tol.: numeric tolerance per coordinate (m); ``set'': object lists must match as sets; otherwise the answer must match exactly. Wt.: sampling weight (\%) before questions that cannot be asked in the scene are skipped. $^\ast$: added for the flight steps.}
\label{tab:app_qa}
\footnotesize
\setlength{\tabcolsep}{4pt}
\begin{tabular}{@{}llL{7.0cm}L{4.3cm}lr@{}}
\toprule
Group & Family & First phrasing (of 10--14) & Answer & Tol. & Wt.\\
\midrule
Environment & occ & Is there anything in the 10\,cm cell at $p$? & yes / no & -- & 5.4\\
 & clear & How far is the nearest surface from $p$? & distance, or ``more than 1.00\,m'' & 0.15 & 3.8\\
 & line & Can the drone fly straight from $a$ to $b$ keeping 0.15\,m from every surface? & yes / no & -- & 5.4\\
 & what\_at & What is at $p$? & ``the \emph{label}'' and its identity token & -- & 6.2\\
 & in\_patch & Which objects are in the 1\,m cube around $p$? & identity tokens & set & 3.1\\
 & line\_goal$^\ast$ & as line, from the drone or a free point to an object's goal point & yes / no & -- & 6.2\\
\midrule
Object geometry & where & Where is $o$? & center $(x,y,z)$ & 0.10 & 3.8\\
 & where\_cat & Where is the \emph{label}? & each identity token with its center & set, 0.10 & 3.1\\
 & size & How big is $o$? & $w\times d\times h$ & 0.10 & 3.1\\
 & top & How high is the top of $o$? & height & 0.10 & 2.3\\
 & land & Can the drone land on $o$? & ``yes, at $(x,y,z)$'' / no & 0.10 & 3.1\\
 & hover & Can the drone hover above $o$? & ``yes, at $(x,y,z)$'' / no & 0.10 & 3.1\\
 & stop$^\ast$ & Where can the drone stop next to $o$? & the stop point nearest the drone & 0.10 & 4.6\\
\midrule
Finding objects & what & What is $o$? (its category word hidden) & category & -- & 3.8\\
 & refer & Which object is \emph{ref}? & identity token & -- & 5.4\\
 & several & as refer, for a category with 2+ objects & ``several:'' and the identity tokens & set & 2.3\\
 & absent & as refer, for a category not in the scene & none & -- & 1.5\\
 & list & Which objects are \emph{labels}? & identity tokens & set & 2.3\\
 & count & How many \emph{labels} are there? & number & -- & 2.3\\
 & refer2$^\ast$ & as refer, with the task generator's expressions (60\%) and among forms (40\%) & identity token & -- & 4.6\\
 & instr$^\ast$ & Which object does this request refer to: ``\emph{instruction}'' & identity tokens (none for a move) & set & 4.6\\
\midrule
Relations & near & What is near $o$? & identity tokens & set & 3.8\\
 & on & What is on $o$? & identity tokens & set & 2.3\\
 & support & What is $o$ on? & identity token, or ``the floor'' & -- & 1.5\\
 & nearest & Which object is closest to $o$? & identity token & -- & 2.3\\
 & odist & How far apart are the centers of $o$ and $o'$? & distance & 0.15 & 1.5\\
 & count\_near & How many \emph{labels} are near $o$? & number & -- & 1.5\\
 & pnear & Which object is closest to the point $p$? & identity token & -- & --\\
 & pdist & How far is $p$ from the surface of $o$? & distance (0.01\,m) & 0.15 & --\\
\midrule
Drone & ddist & How far is the drone from $o$? & distance & 0.15 & 2.3\\
 & dnear & Which object is closest to the drone? & identity token & -- & 1.5\\
 & above & Is $o$ above or below the drone? & above / below & -- & 1.5\\
 & closer & Which is closer to the drone, $o$ or $o'$? & identity token & -- & 1.5\\
\bottomrule
\end{tabular}
\end{table*}

\section{Encoder and sequence details}
\label{app:enc}
\paragraph{Modules.} The encoder turns the 3D map and drone state into tokens that the language model can read. Separate projectors summarize the room's occupied space, each object's shape and appearance, and the drone's pose; an identity table lets the model refer to individual objects. LoRA adapts the language model, while the state MLPs added in stage 2 represent motion and flight history. Table~\ref{tab:app_enc} lists these modules and their sizes.

\begin{table*}[t]
\centering
\caption{Trained modules of stage 1 (104.2\,M parameters) and the state MLPs added in stage 2. $D=2560$ is the width of the language model.}
\label{tab:app_enc}
\small
\begin{tabular}{@{}lL{10.6cm}r@{}}
\toprule
Module & Structure & Parameters\\
\midrule
Scene projector & occupied 10\,cm cells of a 1\,m cube: $W_f\,\mathrm{LN}(\mathbf{f})+E_x+E_y+E_z$ (three $10\times256$ tables) $\to$ 2 transformer layers $\to$ 8 queries $\to$ LN $\to$ MLP $2048\to D\to D$, scaled by $s_B$ & 14.2\,M\\
Object projector & shape, the own cells (up to 256, fullest first): $W\,\mathrm{LN}(\mathbf{f})+W'\,\mathrm{Fourier}(\text{offset})$ $\to$ 2 transformer layers $\to$ 4 queries ($4\times256$); look, the mean feature: LN, linear $1088\to512$; geometry, 34 attributes: Fourier, linear $1394\to512$; concatenation (2048) $\to$ GELU, linear $2048\to D$, GELU, linear $D\to D$, scaled by $s_F$ & 15.5\,M\\
Position and pose & $\phi$: MLP $195\to1024\to D$ on Fourier features of a center (last layer zero at start); pose token: MLP $260\to1024\to D$ on Fourier features of the position and the ceiling height, scaled by $s_D$ & 5.7\,M\\
Identity table & $O\in\mathbb{R}^{1024\times D}$: the rows \texttt{<id\_k>} in the input and the object part of the output softmax & 2.6\,M\\
LoRA & rank 32 on the query, key, value, output, gate, up, and down projections of all 36 layers (252 matrices) & 66.1\,M\\
\midrule
State MLPs (stage 2) & motion token (velocity, flight time) and up to 20 history tokens (position relative to the current position, velocity, age, and a slot embedding) & 4.3\,M\\
\bottomrule
\end{tabular}
\end{table*}

\paragraph{Geometric attributes.} The 34 attributes of an object are, in order: its center (3) and box size (3); its top height (1) and the horizontal extent of its points within 5\,cm of the top (2); its landing spot and the height of the surface there (4); its hover point (3); for each of the four sides $\pm x$, $\pm y$, a viewpoint and whether it is reachable (16); and whether the object can be hovered over and landed on (2). They follow the task goals in Tab.~\ref{tab:app_tasks}, and a quantity that does not exist (a door has no landing spot) is zero with its flag off.

\paragraph{The token sequence.} For flight planning, the model receives a system message, a scene and state message, and an instruction. It then writes the flight chain:
\begin{flushleft}\footnotesize\ttfamily
\hspace*{1em}<|im\_start|>system \emph{prompt}<|im\_end|>\\
\hspace*{1em}<|im\_start|>user Scene: <cube\_1> \dots{} <cube\_N>\\
\hspace*{1em}Objects: <id\_0> \emph{label} <obj\_0> <id\_1> \emph{label} <obj\_1> \dots\\
\hspace*{1em}Drone: <pose> Motion: <motion> History: <history>$\times H$<|im\_end|>\\
\hspace*{1em}<|im\_start|>user \emph{instruction}<|im\_end|>\\
\hspace*{1em}<|im\_start|>assistant \emph{chain}<|im\_end|>
\end{flushleft}
The cube, object, pose, motion, and history placeholders are embeddings produced by the projectors and state MLPs. Each \texttt{<id\_k>} comes from the identity table; labels and the remaining words are text. The system message explains that each scene token describes the occupied 10\,cm cells in a 1\,m cube, each object entry gives its identity, label, shape, appearance, and position, and the drone's state has its own token. It also sets metres as the distance unit and $z$ as the upward direction. For stage 1, the scene message stops after \texttt{<pose>} and is followed by question--answer turns. Objects are listed by distance from the drone, so their identity tokens can change when the drone moves; a chain uses the tokens in its current scene message. At takeoff, the history is the word ``none''.

\section{The flight chain}
\label{app:chain}
The planner writes the target objects first, using their identity tokens; a relative move uses \texttt{Target: none}. It then writes one line per flight leg, naming the action and where that leg should end:
\begin{flushleft}\footnotesize\ttfamily
\hspace*{1em}Leg $i$: \emph{end}
\end{flushleft}
Table~\ref{tab:app_ends} shows the seven kinds of leg endings. Coordinates are written to two decimal places. The final planner writes only these leg ends; the refiner uses them to build the path between stops. Earlier training used a longer format with via points in stage 2 and stage 3a. Stage 3b removed the via points. If a line cannot be parsed, it is ignored; a chain with no valid leg cannot be flown.

\begin{table}[t]
\centering
\caption{The end of a leg. The point is a stop point, hover point, landing spot, viewpoint, or position, as used in the task families of Tab.~\ref{tab:app_tasks}.}
\label{tab:app_ends}
\footnotesize
\setlength{\tabcolsep}{3pt}
\begin{tabular}{@{}L{3.6cm}L{4.2cm}@{}}
\toprule
End & Written by\\
\midrule
\texttt{next to <id\_k> at P} & goto, tour, set, every, compound, among\\
\texttt{above <id\_k> at P} & hover, compound, among\\
\texttt{land on <id\_k> at P} & land, deliver, compound, among\\
\texttt{view <id\_k> from $\pm$x|y at P} & inspect (one leg per side)\\
\texttt{near the person at P} & person\\
\texttt{at P} & move\\
\texttt{return to P} & any task that returns\\
\bottomrule
\end{tabular}
\end{table}

Expert chains use the key points of the expert flight as leg ends, in the order visited. For a mid-flight start, the chain contains only the legs still to be flown.

\section{Safety-aware trajectory refiner}
\label{app:refiner}
The refiner turns the chain's proposed leg ends into a trajectory using the map, task rules, and drone size. It is a deterministic geometric module with no learned parameters. It may move or skip a proposed point and route around obstacles, but it does not change the chosen objects, their order, or the actions.

\paragraph{Accounting for drone size.} Distances in the map are checked after expanding obstacles by a sphere that encloses the drone and lowering the ceiling by the same radius. The radius is 0.426\,m for our 0.76\,m by 0.38\,m quadrotor. Changing the drone's size therefore changes the clearance available to the refiner without changing its planning rules.

\paragraph{Checking and correcting points.} The refiner checks whether each proposed end point meets its task goal, stays in flyable space, and has enough clearance. For example, a stop must be within 0.35\,m of its object, a landing point must lie on a suitable surface, and a point near a person must be 0.8--1.2\,m away. A point that fails a rule or has less than 0.20\,m clearance is moved to the nearest valid point on a 5\,cm grid, usually within 0.80\,m of the proposal. The search can extend to 1.60\,m for a viewpoint that must move around an object. If the refiner cannot find a valid point, it skips that stop and records the change.

\paragraph{Connecting the points.} A clear leg follows the straight segment between its refined ends. Otherwise, the refiner searches the map's free 10\,cm cells for a route around obstacles. For a landing, it approaches a point 0.17\,m above the surface, then descends vertically and climbs back before the next leg. The route is smoothed while keeping the refined end points fixed and checking clearance; if smoothing makes a segment unsafe, the refiner falls back to the safe route. The resulting trajectory is scored against the task goals and sent to the flight controller. A predicted collision prevents a real flight from taking off (Sec.~\ref{sec:real}). On 400 held-out tasks, full refinement raises success from 68.8\% to 90.5\% and lowers collisions from 16.2\% to 1.5\% (Tab.~\ref{tab:refine}).

\section{Training details}
\label{app:train}
Table~\ref{tab:app_train} summarizes the four training runs. All use AdamW ($\beta=(0.9,0.95)$, $\epsilon=10^{-8}$, weight decay 0 for LoRA and 0.01 for the other modules), gradient clipping at norm 1, bf16 autocast, gradient checkpointing, and one node with four H100 GPUs. A check flies or asks held-out items; when the score does not improve by the margin given, all learning rates are halved, and training stops after three such checks in a row. Stage 2 selects by success from the start. Stage 3 selects the checkpoint that maximizes the share of points meeting their goal minus the share within the collision radius, as in Sec.~\ref{sec:training}.

\begin{table*}[t]
\centering
\caption{Training runs. Rates are per parameter group. Held-out checks use layouts of scenes never trained on.}
\label{tab:app_train}
\small
\begin{tabular}{@{}lL{3.5cm}L{3.5cm}L{3.5cm}L{2.8cm}@{}}
\toprule
& Stage 1: questions & Stage 2: expert flights & Stage 3: geometric rewards & Stage 4: clarification head\\
\midrule
Starts from & Ground3D-LMM backbone \cite{harsh2026ground3d} & stage 1 continued with the four flight-step families & trained flight planner & frozen stage-3 planner\\
Trained & LoRA, projectors, identity table (104.2\,M) & LoRA, projectors, identity table, state MLPs (108.5\,M) & LoRA, state MLPs (70.4\,M); coordinate digits only & head (56k)\\
Learning rate & LoRA $10^{-4}$, new $3\times10^{-4}$ & LoRA $5\times10^{-5}$, stage-1 modules $3\times10^{-5}$, state $3\times10^{-4}$ & LoRA $3\times10^{-6}$, state $10^{-5}$ & $3\times10^{-3}$\\
Warm-up & 300 steps & 300 steps & -- & --\\
Batch per GPU & length-matched sequences up to 22k tokens (at most 48) & up to 22k tokens (at most 32); 1 in 5 sequences are questions & $K=8$ samples per point at $T=0.6$; at most 6 points per chain; 4 prompts per GPU per step; imitation loss 0.2 & full batch\\
Data & 7,971 layouts, 8 questions per sequence & 7,906 layouts with tasks; 60\% mid-flight starts & 50\% random starts & 4,702 prompts\\
Check & every 1k steps: 128 rooms, $\approx$1k questions, 29\% unseen phrasings; margin 0.3 points & every 1k steps: 600 tasks, from the start and mid-flight & every 100 steps: 400 held-out tasks; point-goal share minus collision-radius share & every 10 steps: 15\% of the rooms\\
Length & 17k steps, best at 14k (17.5\,h) & 7.1k steps, best at 6k (10.2\,h) & 300 steps & 600 steps (seconds)\\
\bottomrule
\end{tabular}
\end{table*}

\paragraph{Stage 1.} Stage 1 teaches the model to read the 3D map by answering spatial questions whose answers come from the map. The questions cover free space, object geometry, object references, spatial relations, and the drone's position relative to objects (Tab.~\ref{tab:app_qa}). We then add four question families tied to flight decisions, including choosing targets and checking routes. Performance on held-out questions selects the checkpoint used to start stage 2.

\paragraph{Stage 2.} Half of the instructions are replaced by one of their paraphrases and 10\% of the category words of the map block are hidden. A mid-flight sample starts at a random point of the expert flight, with the history of the states before it and the remaining legs as its chain. A training step takes about 3.7\,s and 36.5\,GB per GPU.

\paragraph{Stage 3.} We apply GRPO to one waypoint at a time, using the geometric reward in Sec.~\ref{sec:training}. For each proposed point, we sample eight alternatives at temperature 0.6 while keeping the rest of the chain fixed. The reward checks whether the point meets its leg's goal and how much clearance it has from obstacles; it uses a 0.10\,m collision radius and treats points within 0.80\,m of a person as having zero clearance. Only the coordinate digits receive the GRPO update, while an expert imitation loss with weight 0.2 helps preserve the rest of the plan. Half of the prompts use a random free takeoff point. Training runs for 300 steps.

\section{Clarification details}
\label{app:clar}
\paragraph{Requests.} We make unclear requests from flight tasks with a known intended plan. Starting from a clear instruction, we may replace a specific object with its category, leave out an action, or make the second action of a compound request vague or unstated. This covers requests for one object, several objects, or every object in a category. The original instruction gives the intended target set and action for each leg. The clarification head is fitted on 4,702 requests and tested on 5,790 requests from separate rooms.

\paragraph{Candidate plans.} We keep the flight planner frozen and read its probabilities for the \texttt{Target:} line to find likely sets of objects, including multi-object targets. For each candidate set, we also read the first leg's action; after a chain is written, we can read the actions at later legs. A small head calibrates these probabilities to estimate which plan the user intends. It is trained on the intended target sets and actions using cross-entropy.

\paragraph{Asking the user.} The decision rule in Sec.~\ref{sec:jev} compares flying the most likely plan with asking about the target, the action, or the whole plan. When it asks, the user picks the matching option and the frozen planner completes or revises the chain. If no option matches, the user can rephrase the request. In evaluation, a simulated user makes these choices from the original clear instruction, and a plan is correct when it matches that instruction's objects and actions.

\section{Onboard system}
\label{app:onboard}
\paragraph{Runtime.} The 4-bit planner, clarification head, and trajectory refiner run on the drone's 8\,GB Jetson Orin Nano Super. The merged language model is served by llama.cpp \cite{gerganov2023llamacpp}; the 3D projectors, state MLPs, object identity table, and clarification head run on the same GPU. The refiner runs on the onboard CPU. Sonata features are computed offboard once for each map, while planning and clarification use the resulting map tokens onboard.

\begin{figure*}[t]
\centering
\begin{minipage}[t]{0.325\textwidth}\centering
\includegraphics[width=\linewidth]{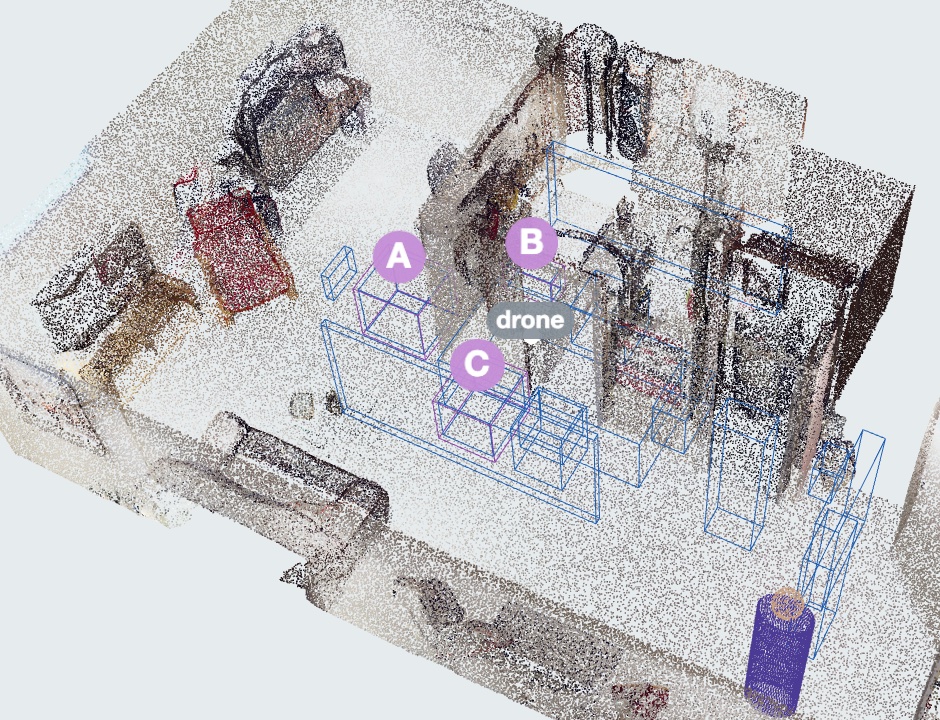}\\
\small(a) ``Land on the chair.''\\[3pt]
\includegraphics[width=\linewidth]{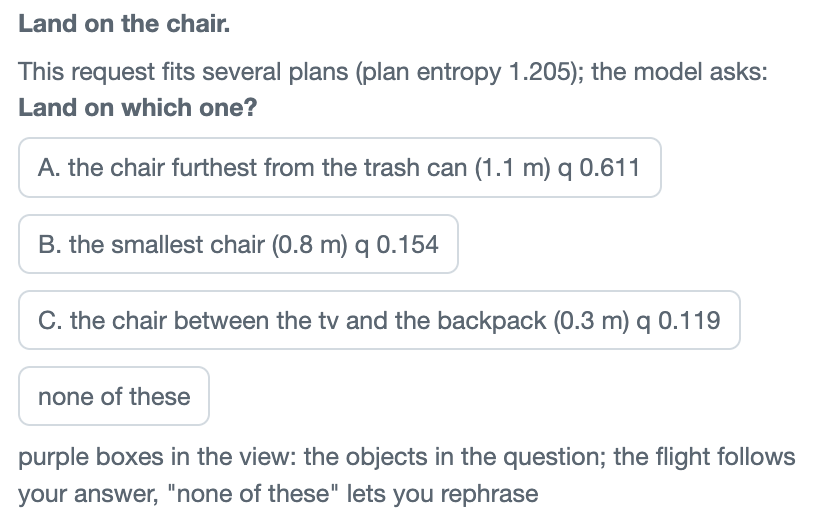}
\end{minipage}\hfill
\begin{minipage}[t]{0.325\textwidth}\centering
\includegraphics[width=\linewidth]{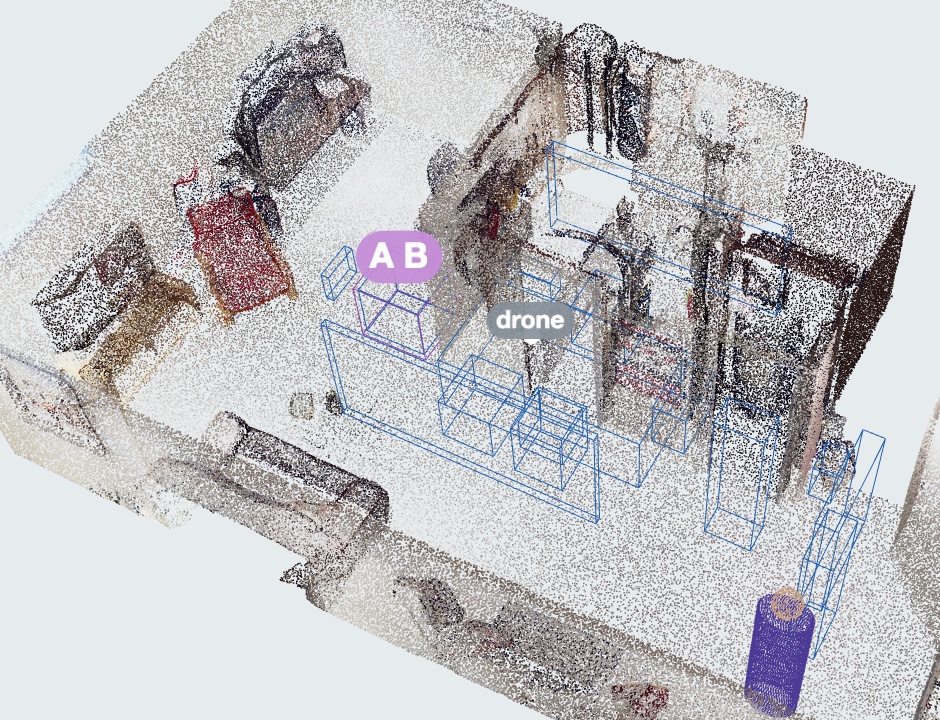}\\
\small(b) ``The chair, please.''\\[3pt]
\includegraphics[width=\linewidth]{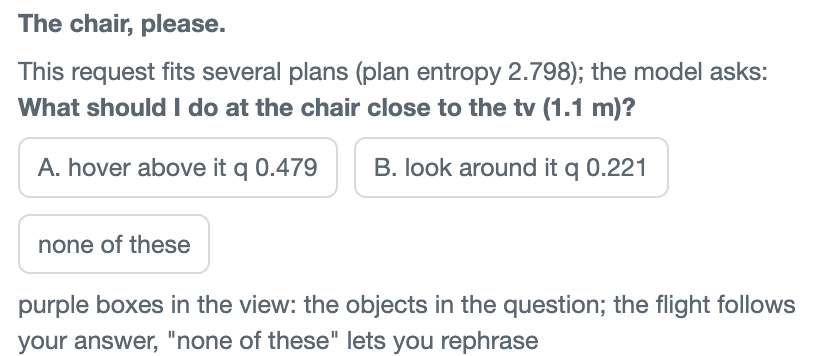}
\end{minipage}\hfill
\begin{minipage}[t]{0.325\textwidth}\centering
\includegraphics[width=\linewidth]{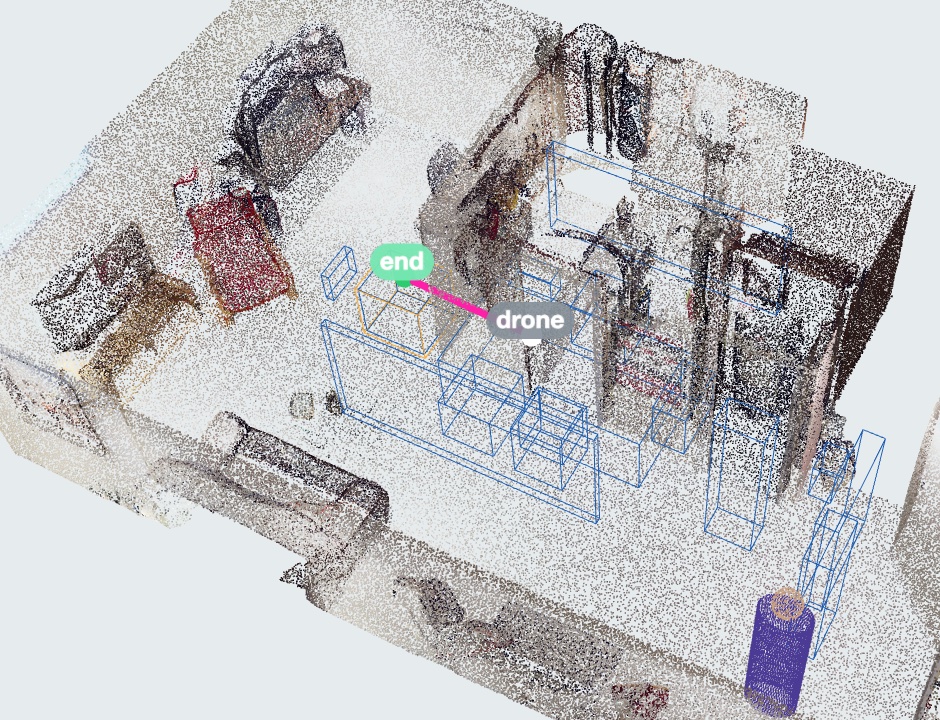}\\
\small(c) after the pick in (b)\\[3pt]
\includegraphics[width=\linewidth]{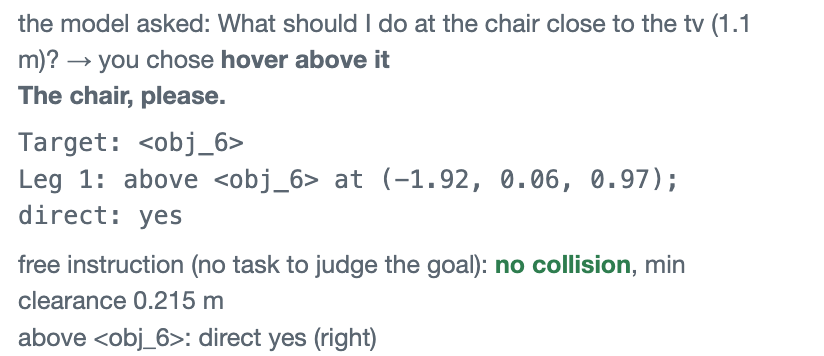}
\end{minipage}
\caption{Onboard operator interface. (a) A category-only request leads the system to ask which chair to land on. (b) A request without an action leads it to ask what to do at the chair. (c) After the user chooses to hover, the interface shows the refined trajectory in magenta, with its end in green.}
\label{fig:app_ui}
\end{figure*}

\paragraph{Operator interface.} A browser client on the drone's network lets the operator enter a request and answer any clarification question (Fig.~\ref{fig:app_ui}). It marks the offered objects on the 3D map and shows the refined trajectory and its clearance after the user makes a choice.

\section{Real flights, flight by flight}
\label{app:real}
Table~\ref{tab:app_real} lists the requests used in the 41 real flights of Sec.~\ref{sec:real}, grouped by scene. The outcomes and aggregate flight measures are reported in Tab.~\ref{tab:real}.

\begin{table*}[t]
\centering
\caption{Real-flight requests in the meeting room, office, and construction area.}
\label{tab:app_real}
\footnotesize
\begin{tabular}{@{}p{0.31\textwidth}@{\hspace{0.02\textwidth}}p{0.31\textwidth}@{\hspace{0.02\textwidth}}p{0.31\textwidth}@{}}
\toprule
\textbf{Meeting room} & \textbf{Office} & \textbf{Construction area}\\
\midrule
\begin{minipage}[t]{\linewidth}\vspace{0pt}
\begin{itemize}[leftmargin=1.1em,itemsep=1pt,topsep=2pt,parsep=0pt]
\item hover above the white table farthest to the white board
\item inspect the white board
\item go check all the tables
\item find the blue chair
\item go to the computer monitor
\item go to the blue book
\item inspect all the orange couches
\item go to the white board, then the orange couch, then come back
\item move two meter along y
\item go to the orange chair closest to the white board
\item where is my green jacket
\end{itemize}
\end{minipage} &
\begin{minipage}[t]{\linewidth}\vspace{0pt}
\begin{itemize}[leftmargin=1.1em,itemsep=1pt,topsep=2pt,parsep=0pt]
\item where is the blue book
\item visit the white side table and the whiteboard, then come back
\item go to the orange lounge chair farthest from the whiteboard
\item hover above the orange lounge chair closest to the whiteboard
\item find all the tables in the scene
\item move 1.5 meters along y
\item visit the coat hanger and the whiteboard, then come back
\item visit all the desks and tables
\item check all the orange chairs in the room
\item hover above the orange lounge chair
\item check all the black office chair
\item move 1 meter up, then 2.8 meters along -x
\item inspect the computer monitor
\item move to the coat, orange lounge then white desk
\item inspect the white board
\end{itemize}
\end{minipage} &
\begin{minipage}[t]{\linewidth}\vspace{0pt}
\begin{itemize}[leftmargin=1.1em,itemsep=1pt,topsep=2pt,parsep=0pt]
\item go to the cabinet, bucket, ladder, and tool box, then go back
\item go to the yellow wet-floor sign closest to the TV, then the yellow wet-floor sign closest to the cart
\item go to the orange lounge chair farthest from the TV
\item hover above the white side table closest to the cardboard box
\item inspect the cart with two tall gas cylinders
\item find the ladder
\item move 2 meters along -x
\item check all the orange lounge chairs
\item where is the yellow wet-floor sign closest to the cart
\item go to the cart with two tall gas cylinders
\item find all the white side tables
\item hover above the orange lounge chair closest to the TV
\item visit the white side table closest to the TV and the cardboard box, then come back
\item inspect the yellow wet-floor sign closest to the TV
\item go to the wet-floor sign
\end{itemize}
\end{minipage}\\
\bottomrule
\end{tabular}
\end{table*}

\end{document}